\documentclass[11pt,a4paper]{article}

\usepackage[margin=1in]{geometry}
\usepackage[T1]{fontenc}
\usepackage{lmodern}
\usepackage{microtype}

\usepackage{cite}
\usepackage{amsmath,amssymb,amsfonts}
\usepackage{graphicx}
\usepackage{textcomp}
\usepackage{booktabs}
\usepackage{multirow}
\usepackage{xcolor}
\usepackage{authblk}
\usepackage{adjustbox}
\usepackage{url}
\usepackage[hidelinks]{hyperref}
\usepackage{float}
\date{}

\begin{document}

\title{Interpretable Candidate Ranking for
Label-Efficient Carotid Ultrasound Annotation Assistance}

\author[1]{Bo Wen\thanks{Email: wxsnbob96@gmail.com}}
\author[2]{Yanda Cheng\thanks{Email: YC2675@cornell.edu}}
\author[1]{Marvin M. Doyley\thanks{Corresponding author: m.doyley@rochester.edu}}

\affil[1]{Department of Electrical and Computer Engineering,
University of Rochester, Rochester, NY, USA}

\affil[2]{Meinig School of Biomedical Engineering,
Cornell University, Ithaca, NY, USA}

\maketitle

\begin{abstract}
Dense pixel-wise annotation remains a major bottleneck for supervised
segmentation in biomedical imaging, particularly when only a small
densely labeled dataset is available. This study presents an
interpretable candidate-ranking framework for label-efficient carotid
ultrasound annotation assistance. Candidate masks are generated
automatically using threshold-based and ellipse-grid procedures and are
represented by image-appearance, boundary-support, geometric,
context/consistency, and candidate-generation source descriptors.
Candidates are then ordered using rule-based scoring or learned ranking
models. We evaluated 1100 carotid ultrasound images using
group-disjoint five-fold cross-validation. Automatic candidate-mask
generation achieved a mean candidate-pool oracle Dice of 0.749, with
candidate-generation failure in 2.27\% of images. Rule-based Score-v3
achieved a mean Top-1 Dice of 0.455, whereas the random-forest
regressor achieved 0.662 and reduced the correction-area ratio from
0.977 to 0.561. In the matched low-label comparison, the
random-forest regressor achieved higher Dice and lower correction-area
ratio than the supervised U-Net at the 1\% and 5\% nominal label
fractions. At 20\% nominal labels and above, the U-Net achieved both
higher Dice and lower correction-area ratio. U-Net results were based
on one label-subsampling repeat per nominal label fraction. These
results support candidate ranking as an annotation-assistance strategy
when dense labels are very limited, rather than as a replacement for
fully supervised segmentation.
\end{abstract}


\section{Introduction}
\label{sec:introduction}

Pixel-wise annotation remains a major bottleneck for
supervised segmentation in biomedical imaging. Supervised segmentation
networks can achieve strong performance when sufficiently large and
representative labeled datasets are available
~\cite{hesamian2019deep,liu2021review,minaee2021image,wang2022medical,xu2024advances}.
However, many biomedical imaging studies begin with only a small, densely labeled dataset. This limitation is particularly important in
ultrasound imaging, where image appearance varies with operator
technique, acquisition settings, local anatomy, and image quality
~\cite{herath2025systematic,brattain2018machine}. Manual delineation can
therefore be time-consuming, and target boundaries may remain ambiguous
even for experienced annotators~\cite{webb2021comparing,wu2024calibrate}.

Carotid ultrasound is widely used for vascular assessment because it is
non-ionizing, portable, and relatively inexpensive. Accurate delineation
of carotid structures supports vascular measurements and longitudinal
assessment
~\cite{de2008measurement,kyriacou2010review,latha2020carotid}.
However, carotid B-mode segmentation remains challenging because vessel
boundaries may be weak or incomplete, nearby hypoechoic structures can
resemble the lumen, and local image contrast varies across scans
~\cite{jain2024exploring,xie2020vessel,ottakath2023ultrasound}. These
factors make dense annotation costly and create a practical barrier to
training fully supervised segmentation models on new or site-specific
datasets~\cite{yoon2024domain}.

Fully supervised convolutional and transformer-based networks are widely
used for medical image segmentation
~\cite{ronneberger2015u,xie2020vessel,chen2024transunet,cao2022swin}.
Their performance, however, depends on the availability and
representativeness of dense training masks. Several label-efficient
strategies have therefore been explored, including semi-supervised
segmentation, self-supervised pretraining, active learning, and
interactive segmentation
~\cite{wang2022semi,azizi2021big,gaillochet2023active,huang2024efficient}.
These approaches address different parts of the annotation problem:
semi-supervised and self-supervised methods reduce dependence on labeled
training data, active learning selects images for annotation, and
interactive methods incorporate user input during segmentation
refinement~\cite{su2024mutual}. Here, we focus on a complementary
problem: obtaining a useful mask initialization from a small
labeled set before a reliable pixel-wise segmentation model
can be trained.

We formulate this setting as annotation assistance through candidate
generation and ranking. Rather than learning a direct image-to-mask
mapping from a small labeled set, the framework first generates a
constrained pool of candidate masks from image-derived cues and a simple
vessel-shape prior. A ranking model then orders these candidates for Top-1
selection or Top-$K$ review. This formulation is compatible with
human-in-the-loop annotation workflows
~\cite{kumar2024applications,monarch2021human}. Candidate selection is therefore restricted to masks in the generated
pool. In addition, ranking is based on
explicit image- and shape-derived descriptors that can be inspected
individually and evaluated through feature-group ablation.

In this study, candidate masks were generated using two mechanisms:
intensity-based thresholding of hypoechoic image regions and an
ellipse-grid procedure that provided simple vessel-shaped alternatives
~\cite{nain2004vessel,slabaugh2005graph}. Each candidate was described
using local ring contrast, boundary support, geometric descriptors,
context and consistency features, and candidate-generation source
information. Candidates were then ordered using either rule-based
scoring or learned ranking models. Ground-truth masks were not used during candidate-mask generation; they
were used only afterward for feature-separability analysis, training of
the learned ranking models, supervised U-Net training, and evaluation.

This formulation separates two questions that are coupled in direct
segmentation: whether the generated candidate pool contains a high-overlap candidate
mask and whether the ranking model can select it. We evaluated the first
question using the candidate-pool oracle and the second using Top-1
ranking performance. We also evaluated the best Dice available within the Top-$K$ ranked
candidates (oracle at $K$), the contribution of different feature
groups, and the performance of a supervised U-Net under matched nominal
label budgets. Correction-area ratio was used as a proxy for potential
annotation burden rather than as a direct measure of human editing
effort. Experiments were performed on 1100 carotid ultrasound images
using group-disjoint five-fold cross-validation.

The contributions of this work are as follows:
\begin{enumerate}
    \item We formulate carotid ultrasound annotation assistance as a
    candidate-generation and ranking problem in which ground-truth masks
    are not used during candidate-mask generation.

    \item We combine threshold-based and ellipse-grid candidate-mask generation
    and evaluate candidate-pool coverage using the candidate-pool oracle
    and Top-$K$ analysis.

    \item We develop explicit image-appearance, boundary-support,
    geometric, context/consistency, and candidate-generation source descriptors
    for rule-based and learned candidate ranking, and evaluate their
    contributions through feature-group ablation.

    \item We compare the learned ranking model with a supervised U-Net
    under matched nominal label budgets and evaluate both segmentation
    overlap and correction-area ratio to characterize the intended
    annotation-assistance setting.
\end{enumerate}

The remainder of this paper describes the candidate-generation and
ranking methods, presents the experimental results, discusses the
operating regime and limitations of the approach, and summarizes the
main conclusions.

\section{Methods}
\label{sec:methods}

This section describes the CCAUI dataset and image preprocessing,
automatic candidate-mask generation, feature extraction, candidate
ranking, feature-group ablation, the intended annotation review
workflow, the supervised U-Net comparison, and the evaluation metrics. For each B-mode image, two automatic procedures generate a pool of binary candidate masks without using the corresponding ground-truth mask. Image-appearance, mask-geometry, and candidate-generation features are then computed for each mask. A ranking model assigns a score to every candidate mask and uses these scores to order the candidates for Top-1 selection or Top-$K$ review. 

\begin{figure}
    \centering
    \includegraphics[width=0.95\textwidth]{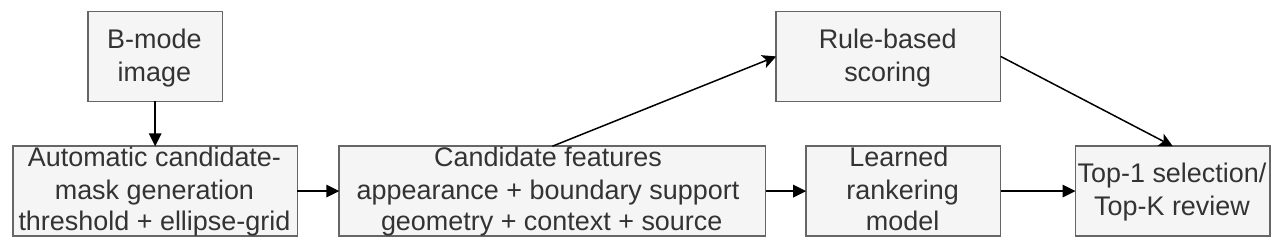}
    \caption{Overview of the candidate-ranking framework for carotid ultrasound annotation assistance. Automatic candidate-mask generation combines threshold-based and ellipse-grid candidates. Image-appearance, boundary-support, geometry, and candidate-generation source features are computed for each mask. Rule-based scoring or a learned ranking model then orders the masks for Top-1 selection or Top-$K$ review. Ground-truth masks are not used for candidate-mask generation; they
are used only for feature-separability analysis, training of learned ranking models, supervised U-Net training, and evaluation.}
    \label{fig:pipeline}
\end{figure}

\subsection{CCAUI Dataset and Image Preprocessing}

Experiments used the public Common Carotid Artery Ultrasound Images
(CCAUI) dataset~\cite{momot2022ccaui}. The dataset contains 1100
carotid ultrasound images acquired from 11 subjects using a Mindray
UMT-500Plus ultrasound system with an L13-3s linear probe. Each subject
was examined at least once on both the left and right sides. The original
ultrasound time series were stored in DICOM format and were converted to
PNG images and cropped by the dataset provider. The released images have
a resolution of $709\times749\times3$ pixels. Corresponding segmentation
masks were delineated by a technician and verified by an expert. We refer
to these masks as ground-truth masks throughout this study. The three-channel PNG images were converted to single-channel grayscale images before subsequent processing.

For notation, $I_i \in \mathbb{R}^{H \times W}$ denotes the $i$-th processed
ultrasound image, and $M_i \in \{0,1\}^{H \times W}$ denotes its corresponding
ground-truth mask. For preprocessing and feature computation, each grayscale B-mode image
was robustly normalized to $[0,1]$ using the 0.5th and 99.5th intensity
percentiles as the lower and upper limits, respectively; values outside
these limits were clipped. This normalized image was used for
region-of-interest estimation, gradient computation, and candidate
feature extraction. Threshold-based candidate generation additionally
used percentile-windowed representations of the grayscale image, as
described below. 
Ground-truth masks were not used for image normalization or
candidate-mask generation. They were used for feature-separability
analysis, to derive candidate Dice targets for learned ranking, to train
the supervised U-Net baseline, and for evaluation.
\subsection{Automatic Candidate-Mask Generation}

The purpose of this stage was to generate several possible vessel masks from each grayscale B-mode image before learned ranking. The two procedures first generated binary candidate masks that were subsequently merged and deduplicated. The final retained candidate pool for image $I_i$ is denoted by
\begin{equation}
\mathcal{C}_i = \{C_{i1}, C_{i2}, \ldots, C_{iN_i}\},
\end{equation}
where $C_{ij} \in \{0,1\}^{H\times W}$ is the $j$-th retained
binary candidate mask and $N_i$ is the number of masks retained for
that image. Threshold-based generation supplied image-adaptive masks from hypoechoic regions, whereas ellipse-grid generation supplied masks based on a simple transverse-vessel shape prior.

\subsubsection{Threshold-Based Candidate Masks}

Threshold-based generation was used to identify hypoechoic regions that
could represent the vessel lumen. To generate candidate masks across
different intensity ranges, five percentile-windowed image
representations were created from each grayscale B-mode image. For each
representation, the lower intensity limit was set to the 1st, 5th,
10th, 20th, or 30th percentile of the image intensity distribution,
while the upper limit was fixed at the 99.5th percentile. Intensities
within each interval were linearly rescaled to $[0,1]$, and values
outside the interval were clipped to 0 or 1.

A region of interest was estimated from the robustly normalized image.
Pixels with normalized intensity greater than 0.03 were retained,
connected regions smaller than 2000 pixels were removed, and binary
closing was performed using a disk-shaped structuring element with a
radius of 15 pixels. After hole filling, the largest connected region
was retained and eroded using a disk with a radius of 3 pixels.

Within this region of interest, each percentile-windowed representation
was thresholded at the 5th, 10th, 15th, 20th, 25th, and 30th
percentiles of its ROI intensity distribution. Pixels with intensity
less than or equal to each threshold were retained as hypoechoic
foreground regions. Connected regions smaller than 375 pixels were
removed, followed by binary opening with a disk radius of 2 pixels,
binary closing with a disk radius of 5 pixels, and hole filling.

Connected components were retained when their area was between
3000 and 35000 pixels, solidity was at least 0.5, eccentricity was at
most 0.95, bounding-box height and width were each at least 15 pixels
and no more than 80\% of the corresponding image dimension, and the
bounding-box aspect ratio was between 0.25 and 4.0. Solidity was defined
as the component area divided by the area of its convex hull, and
eccentricity described the elongation of the equivalent ellipse.

\subsubsection{Ellipse-Grid Candidate Masks}

Ellipse-grid generation provided vessel-shaped alternatives when image thresholding produced fragmented or ambiguous regions. Candidate centers were sampled from 15\% to 85\% of the image height and width at 24-pixel intervals. For each center, the vertical and horizontal semi-axis lengths were independently selected from $\{10, 20, 30, 40, 50, 60\}$ pixels, and rotation was fixed at $0^{\circ}$. 

Ellipses extending beyond the image bounds, having an area outside 3000--35000 pixels, or having eccentricity greater than 0.9 were discarded. When more than 80 ellipse-grid masks satisfied these conditions, 80 masks were retained by uniform sampling across the generated list.

Before deduplication, the threshold-based and ellipse-grid masks were
combined into a raw candidate pool:
\begin{equation}
\mathcal{C}^{\mathrm{raw}}_i
=
\mathcal{C}^{\mathrm{thr}}_i
\cup
\mathcal{C}^{\mathrm{ell}}_i.
\end{equation}
The candidate-generation source was retained for feature extraction because the two procedures encode different assumptions about image appearance and vessel shape.

\subsection{Candidate Feature Extraction}

Each candidate was a binary mask, but the ranking models did not use the mask pixels directly as the feature vector. Instead, features were computed from the image--candidate pair. Appearance features described intensities and gradients within or near the mask, geometry features described the mask shape and location, and the candidate-generation feature recorded how the mask was produced. For candidate mask $C_{ij}$ in image $I_i$, this relationship was written as
\begin{equation}
\mathbf{x}_{ij} = f(I_i, C_{ij}),
\end{equation}
where $f(\cdot)$ is the feature-extraction function and
$\mathbf{x}_{ij}$ is the resulting vector of appearance,
boundary-support, geometric, context/consistency, and
candidate-generation source descriptors.

\begin{figure}
    \centering
    \includegraphics[width=0.95\textwidth]{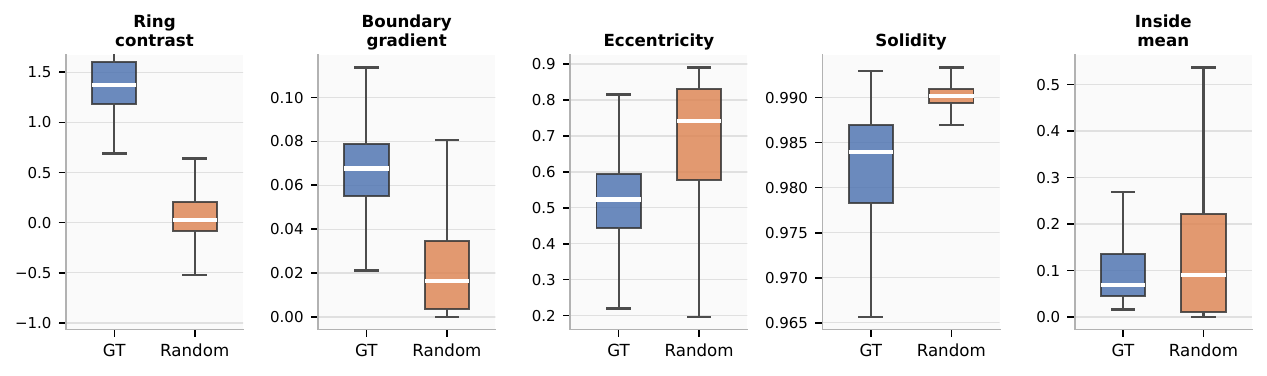}
    \caption{Distributions of feature descriptors computed for CCAUI ground-truth masks and random ellipse controls. The panels compare ring contrast, boundary-gradient magnitude, eccentricity, solidity, and mean intensity inside the mask. Random ellipses provide controls for examining feature separability; they are not candidate-ranking outputs.}
    \label{fig:feature_separability}
\end{figure}

The image-appearance and shape descriptors used for the
feature-separability analysis were also computed for the ground-truth
masks and random ellipse controls. Their distributions were compared
to examine whether these descriptors differed between ground-truth
vessel masks and random controls (Fig.~\ref{fig:feature_separability}).

For the feature-separability analysis, 20 random ellipse controls were
generated for each image. Their target areas were sampled from
0.75--1.25 times the corresponding ground-truth mask area, and their
aspect parameters, centers, and orientations were randomly sampled
within the image bounds. A random ellipse was retained only when its
realized area was between 0.5 and 1.5 times the ground-truth mask area
and its IoU with the ground-truth mask was at most 0.05. These controls
were used only for feature-separability analysis and were not included
in candidate ranking.

\subsubsection{Local Ring Contrast}

Local ring contrast was used to measure whether the candidate interior
was darker than its immediate surroundings. For candidate mask $C$, a
surrounding ring $R_{\mathrm{ring}}(C)$ was formed by dilating the mask
with a disk-shaped structuring element of radius 7 pixels and removing
the original mask from the dilated region. Let
$\mu_{\mathrm{in}}(C)$ denote the mean intensity inside the candidate,
and let $\mu_{\mathrm{ring}}(C)$ and
$\sigma_{\mathrm{ring}}(C)$ denote the mean and standard deviation of
intensity within the surrounding ring. Ring contrast was computed as

\begin{equation}
\Delta_{\mathrm{ring}}(C)
=
\frac{
\mu_{\mathrm{ring}}(C)-\mu_{\mathrm{in}}(C)
}{
\sigma_{\mathrm{ring}}(C)+10^{-6}
}.
\end{equation}

Larger positive values indicate that the candidate interior is darker
than its local surroundings relative to the intensity variation in the
surrounding tissue.

\subsubsection{Boundary Support}

Boundary information was used to distinguish candidate masks when parts
of the vessel contour were visible but intensity thresholding alone was
ambiguous. A Sobel gradient-magnitude image was computed from the
robustly normalized B-mode image. For candidate mask $C$, its outer
boundary $\partial C$ was identified, and boundary support was defined
as the mean gradient magnitude along this contour:

\begin{equation}
B(C)
=
\frac{1}{|\partial C|}
\sum_{\mathbf{p}\in\partial C}
G(I)(\mathbf{p}),
\end{equation}

where $G(I)(\mathbf{p})$ denotes the Sobel gradient magnitude at boundary
pixel $\mathbf{p}$ and $|\partial C|$ is the number of pixels on the
outer contour. Larger values indicate stronger image-gradient support
along the candidate boundary.

\subsubsection{Geometric and Candidate-Generation Source Features}

Geometric information was included so that the ranking model could
compare candidate size, shape, and position in addition to image
appearance. The geometric descriptors computed from each binary mask
were area, circularity, eccentricity, solidity, bounding-box width
and height, centroid coordinates, and the distance from the candidate
centroid to the nearest image border. These quantities characterized
candidate size, compactness, elongation, location, and proximity to
the image boundary; they were not treated as standalone evidence that
a candidate was correct. Candidate-generation source was retained as
a categorical descriptor distinguishing threshold-based from
ellipse-grid masks.

\subsubsection{Context and Consistency Features}
Additional features quantified the consistency of a candidate across
intensity windows, angular sectors, and neighboring candidates. These context features were computed on the raw candidate pool before
deduplication.
Cross-window consistency was defined as the mean of up to the four
largest pairwise Dice overlaps between a candidate and threshold-based
candidates generated from other percentile windows. Contrast stability
was computed as the mean ring contrast across the five
percentile-windowed representations minus 0.5 times its standard
deviation. Boundary-gradient stability was computed as the mean gradient
magnitude along the candidate boundary minus 0.5 times the standard
deviation of the boundary-gradient values.

For these context features, a morphological boundary band was defined
as the exclusive-or of a radius-1 dilation and a radius-1 erosion of
the candidate mask. Strong-edge pixels were defined using the 80th
percentile of the Sobel gradient magnitude. Edge coverage was the
fraction of boundary-band pixels above this threshold.
The boundary band was also divided into 16 angular sectors; edge
uniformity was computed as the mean sector-wise boundary gradient minus
0.5 times its standard deviation.

The candidate interior and surrounding ring were similarly divided into
16 angular sectors. Contrast coverage was the fraction of valid sectors
for which the surrounding ring was brighter than the candidate
interior, and the contrast-sector score was the mean sector-wise
contrast minus 0.5 times its standard deviation. Candidate clustering
was quantified by the number of other candidates having pairwise Dice
overlap greater than 0.5.
\subsection{Candidate Merging and Deduplication}

After features were computed for the candidates in the raw pool,
highly redundant masks were removed. To determine which candidate to
retain when two masks strongly overlapped, each mask was first assigned
a preliminary priority score

\begin{equation}
s_{\mathrm{pre}}(C)
=
\Delta_{\mathrm{ring}}(C)
+
B(C)
+
A_{\mathrm{prior}}(C),
\end{equation}

where $\Delta_{\mathrm{ring}}(C)$ is the standardized ring-contrast
feature, $B(C)$ is the mean boundary-gradient support, and
$A_{\mathrm{prior}}(C)$ is a soft area prior.

The area-prior score was 1 for candidates with areas between
9000 and 18000 pixels. Outside this preferred range, the score decreased
exponentially with distance from the nearest range boundary:

\begin{equation}
A_{\mathrm{prior}}(C)
=
\begin{cases}
1, & 9000 \le |C| \le 18000,\\
\exp[-d(C)/4500], & \mathrm{otherwise},
\end{cases}
\end{equation}

where $d(C)=9000-|C|$ for $|C|<9000$ and $d(C)=|C|-18000$ for $|C|>18000$.
The 3000--35000-pixel criterion therefore served as a broad
admissible area range during candidate generation, whereas the
narrower 9000--18000-pixel interval was used only as a soft ranking
preference.

Candidates were sorted in descending order of
$s_{\mathrm{pre}}(C)$. A candidate was retained only if its Dice overlap
with every previously retained candidate was at most 0.85. When two
candidates had Dice overlap greater than 0.85, only the candidate with
the higher preliminary priority was retained. The retained masks formed the final candidate pool
$\mathcal{C}_i$ used for subsequent scoring, learned ranking, and
evaluation.

\subsection{Rule-Based Candidate Scoring}

Before training a learned ranking model, candidate masks were ranked
using three progressively refined rule-based scores. These scores used
only image-derived and candidate-derived quantities and did not use
ground-truth masks or candidate Dice values.

For most score components, feature values were robustly normalized
within the candidate pool of each image. For a feature value $x$, the
5th and 95th percentiles across candidates, $q_5$ and $q_{95}$, were
used to compute

\begin{equation}
\tilde{x}
=
\operatorname{clip}
\left(
\frac{x-q_5}{q_{95}-q_5},
0,1
\right).
\end{equation}

If $q_{95}\leq q_5$, finite values for that feature were assigned a
normalized value of 0.5. For eccentricity, the normalized value was
inverted so that lower eccentricity received a larger score. The
area-prior and cross-window consistency terms were already bounded
between 0 and 1 and were used directly.

For compact notation, let
$\phi_{\mathrm{r}}$ denote normalized ring contrast,
$\phi_{\mathrm{e}}$ denote normalized boundary-gradient support,
$\phi_{\mathrm{c}}$ circularity,
$\phi_{\mathrm{s}}$ solidity,
$\phi_{\mathrm{q}}$ inverse eccentricity, and
$\phi_{\mathrm{x}}$ cross-window consistency.
The first rule-based score combined local appearance, shape, and
cross-window consistency:

\begin{equation}
\begin{aligned}
s_{\mathrm{v1}}(C)=&
0.35\phi_{\mathrm{r}}
+0.25\phi_{\mathrm{e}}
+0.10\phi_{\mathrm{c}}\\
&+0.10\phi_{\mathrm{s}}
+0.10\phi_{\mathrm{q}}
+0.10\phi_{\mathrm{x}} .
\end{aligned}
\label{eq:score_v1}
\end{equation}

Score-v2 placed greater emphasis on feature stability. Let
$\phi_{\mathrm{cs}}$ denote contrast stability across the
percentile-windowed representations,
$\phi_{\mathrm{bs}}$ the boundary-gradient stability term,
and $\phi_{\mathrm{a}}$ the soft area prior. Score-v2 was

\begin{equation}
\begin{aligned}
s_{\mathrm{v2}}(C)=&
0.25\phi_{\mathrm{cs}}
+0.20\phi_{\mathrm{bs}}
+0.20\phi_{\mathrm{a}}\\
&+0.15\phi_{\mathrm{c}}
+0.10\phi_{\mathrm{q}}
+0.10\phi_{\mathrm{x}} .
\end{aligned}
\label{eq:score_v2}
\end{equation}

The final rule-based score incorporated spatial consistency of contrast
and boundary support around the candidate contour. Let
$\phi_{\mathrm{sc}}$ denote the sector-wise contrast score,
$\phi_{\mathrm{cc}}$ contrast coverage,
$\phi_{\mathrm{ec}}$ edge coverage,
$\phi_{\mathrm{eu}}$ edge uniformity, and
$\phi_{\mathrm{cl}}$ candidate-cluster consensus. Score-v3 was

\begin{equation}
\begin{aligned}
s_{\mathrm{v3}}(C)=&
0.20\phi_{\mathrm{sc}}
+0.15\phi_{\mathrm{cc}}
+0.20\phi_{\mathrm{ec}}\\
&+0.10\phi_{\mathrm{eu}}
+0.15\phi_{\mathrm{a}}
+0.10\phi_{\mathrm{cl}}\\
&+0.05\phi_{\mathrm{q}}
+0.05\phi_{\mathrm{x}} .
\end{aligned}
\label{eq:score_v3}
\end{equation}

Candidates were ordered in descending score, and the highest-scoring
candidate was used as the Top-1 rule-based selection.

\subsection{Learned Candidate Ranking}

Learned ranking models were trained to predict candidate quality from
the extracted features. One training sample consisted of a candidate
feature vector $\mathbf{x}_{ij}$ and a target derived from the overlap
between candidate mask $C_{ij}$ and its corresponding ground-truth mask
$M_i$. The Dice target was

\begin{equation}
D_{ij}
=
\frac{2|C_{ij} \cap M_i|}{|C_{ij}| + |M_i|}.
\end{equation}
Regression models were trained to predict the continuous target
$D_{ij}$ from $\mathbf{x}_{ij}$. Classification models were trained
to predict whether $D_{ij}\geq0.7$. At test time, regression models
ranked candidates by predicted Dice, whereas classification models
ranked candidates by the predicted probability of meeting the
$0.7$ Dice criterion. In either case, the model output was used as
the candidate-quality score.
\begin{equation}
\hat{C}_{i}^{\mathrm{learned}}
=
\arg\max_{C_{ij}\in\mathcal C_i}
g_{\theta}(\mathbf{x}_{ij}),
\end{equation}
where $g_{\theta}$ denotes the learned ranking model.

We evaluated linear regression, logistic regression, random-forest classification~\cite{breiman2001random}, gradient-boosting regression~\cite{friedman2001greedy}, and random-forest regression~\cite{breiman2001random}. For the final learned-model comparison, the input feature matrix
retained interpretable ring/contrast, boundary-support, geometric,
candidate-generation source, and candidate-cluster descriptors.
Percentile-window/display-related descriptors and rule-based
composite score columns were excluded from the learned-model inputs. The random-forest regressor was used for the subsequent feature-group ablation and label-efficiency experiments.

The dataset provider reports 11 subjects. The processing pipeline,
however, yielded 38 filename-derived grouping identifiers based on
the prefix preceding \texttt{\_slice\_} in each image filename.
Because these identifiers were the units used to construct the folds
and were not assumed to map one-to-one to the 11 subjects, we describe
the cross-validation procedure as group-disjoint rather than
subject-level.

Learned ranking models were evaluated using these group-disjoint
five-fold assignments. For each fold, candidates from four folds
were used for model training and candidates from the remaining fold
were used for held-out evaluation. No grouping identifier or image
appeared in both the training and held-out sets within a fold.

The random-forest regressor used 300 trees, no maximum tree depth,
a minimum leaf size of 2, and $\sqrt{p}$ candidate features considered
at each split, where $p$ is the number of input features. A base random
seed of 42 was used, with deterministic fold-specific model seeds
derived from the fold index. The same random-forest hyperparameters
were used across folds, and no fold-specific hyperparameter optimization
was performed.

\subsection{Candidate-Pool Upper Bound and Top-$K$ Analysis}

To evaluate candidate generation independently of ranking, we computed
the maximum Dice available in each candidate pool. We refer to this
ground-truth-dependent quantity as the candidate-pool oracle:
\begin{equation}
D_i^{\mathrm{oracle}}
=
\max_{C_{ij} \in \mathcal{C}_i}
\mathrm{Dice}(C_{ij}, M_i).
\end{equation}
The candidate-pool oracle is an upper bound for the fixed candidate
pool. Because it requires the ground-truth mask, it is used only for
analysis and is not a deployable selection method.

For review of more than one ranked mask, we also computed the best Dice among the top $K$ candidates returned by the ranking method. This quantity, referred to as oracle at $K$, was
\begin{equation}
D_i^{\mathrm{oracle@}K}
=
\max_{C_{ij} \in \mathrm{TopK}(\mathcal{C}_i)}
\mathrm{Dice}(C_{ij}, M_i).
\end{equation}
This measure determines whether a high-overlap mask appears within a small ranked set that could be presented to an annotator. As with the candidate-pool oracle, it is computed using the ground-truth mask and is used only for analysis. Top-$K$ performance was evaluated for $K=3$ and $K=5$.

\subsection{Intended Annotation Review Workflow}

The ranking model orders the generated candidate masks from highest to
lowest predicted quality. In the intended annotation workflow, the
Top-1 candidate provides an initial contour that an annotator may
accept, correct, or reject. When a single initialization is
insufficient, a small Top-$K$ set can be presented so that the annotator
can select a more suitable starting mask. The present study did not
include a prospective human-reader experiment. Potential annotation burden was approximated using the correction-area
proxy described below; human editing time, number of interactions,
cognitive effort, and user preference were not measured.

\subsection{Feature-Group Ablation}

Feature-group ablation was used to determine which descriptors supplied
useful information to the random-forest ranking model. We compared four
feature configurations: all interpretable features; all features except
geometry; all features except ring-contrast and boundary-support
descriptors; and geometry plus candidate-generation source only. These configurations are denoted by
\begin{equation}
\begin{aligned}
\mathcal{F} \in
\{&
\mathcal{F}_{\mathrm{all\ interpretable}},
\mathcal{F}_{\mathrm{no\ geometry}}, \\
&
\mathcal{F}_{\mathrm{no\ ring/boundary}},
\mathcal{F}_{\mathrm{geometry+source}}
\}.
\end{aligned}
\label{eq:feature_groups}
\end{equation}
For all four configurations, the generated candidate masks,
group-disjoint five-fold assignments, random-forest hyperparameters,
and candidate Dice targets were unchanged. Only the feature columns
supplied to the ranking model were varied.

\subsection{Supervised U-Net Low-Label Baseline}

We used a supervised U-Net as a direct pixel-wise segmentation baseline
under the same nominal label budgets used to train the random-forest
ranking model. The U-Net was implemented separately from the candidate-ranking
pipeline and used the same processed B-mode images and ground-truth
masks. Candidate masks, candidate features, and ranking-model outputs
were not provided to the U-Net.

Cross-validation used the same 38 filename-derived grouping units and
group-disjoint five-fold assignments used for learned ranking. For each
fold, 7--8 groups were held out for testing. Of the remaining 30--31
groups, 20\% were assigned to validation using a fixed random seed,
leaving 24--25 groups for fitting. This produced 6 validation groups
in every fold. No grouping unit appeared in more than one of the
fitting, validation, or test sets.

The nominal labeled-data fractions were

\begin{equation}
\mathcal{P}
=
\{1\%, 5\%, 10\%, 20\%, 50\%, 100\%\}.
\end{equation}

For each fraction $\rho\in\mathcal{P}$, the target number of labeled
training images was defined as $\rho$ times the number of images in the
fitting pool. Complete fitting groups were randomly selected using a
fixed seed until the number of selected images reached or exceeded this
target. Consequently, all images belonging to a selected group were
included in training, and the realized labeled-image fraction could be
slightly larger than the nominal target, particularly at the lowest
label fractions. The validation and held-out test sets were unchanged
across label fractions within a fold. One label-subsampling repeat was
used for each fraction.

The supervised baseline was a two-dimensional U-Net that accepted one
grayscale B-mode input channel and returned one foreground-logit channel
representing the target mask. The network used 32 base channels and a
depth of 4. Batch normalization~\cite{ioffe2015batch} was enabled,
bilinear upsampling~\cite{long2015fully} was used, and dropout was set
to 0. The final layer returned logits without an activation layer; a
sigmoid converted the logits to foreground probabilities during loss
calculation and prediction. Images and masks were resized to
$256\times256$ pixels.

Training-time augmentation exposed the fitting images to modest
geometric and intensity variation. Random horizontal flipping was
applied with probability 0.5, and in-plane rotation was sampled
uniformly from $[-10^{\circ},10^{\circ}]$. These spatial transformations
were applied synchronously to the image and mask, using bilinear
interpolation for the image and nearest-neighbor interpolation for the
mask. Brightness and contrast factors were each sampled uniformly from
$[0.9,1.1]$ and were applied only to the image. Augmentation was
disabled for validation and held-out testing. Sample-level randomness
was deterministic, with a fixed random seed derived from the fold seed
and sample index.

The model was trained using a combined binary cross-entropy and soft
Dice loss~\cite{milletari2016v}:

\begin{equation}
\mathcal{L}
=
\lambda_{\mathrm{BCE}}\mathcal{L}_{\mathrm{BCE}}
+
\lambda_{\mathrm{Dice}}\mathcal{L}_{\mathrm{Dice}},
\end{equation}

where $\lambda_{\mathrm{BCE}}=0.5$ and
$\lambda_{\mathrm{Dice}}=0.5$ in all experiments. The soft Dice loss
was defined as

\begin{equation}
\mathcal{L}_{\mathrm{Dice}}
=
1 -
\frac{
2\sum_{\mathbf{p}} P(\mathbf{p})M(\mathbf{p}) + \epsilon
}{
\sum_{\mathbf{p}} P(\mathbf{p}) + \sum_{\mathbf{p}} M(\mathbf{p}) + \epsilon
},
\end{equation}

where $P=\sigma(h_{\theta}(I))$ denotes the predicted
foreground-probability map, $M$ denotes the ground-truth mask, and
$\epsilon=10^{-6}$.

AdamW optimization~\cite{loshchilov2017decoupled} was used with a
learning rate of $10^{-3}$, weight decay of $10^{-4}$, batch size of 8,
and gradient clipping at 1.0. The learning rate was adjusted using
\texttt{ReduceLROnPlateau}, with validation Dice as the monitored
metric, a multiplicative factor of 0.5, and a patience of 8 epochs.
Training was run for up to 100 epochs and stopped early if validation
Dice failed to improve for 20 consecutive
epochs~\cite{prechelt1998automatic}. The checkpoint with the highest
validation Dice was restored for held-out testing. Mixed-precision
training was used on CUDA when enabled. All U-Net training experiments
were performed on an NVIDIA A40 GPU.

At test time, the predicted probability map was thresholded at 0.5 to
obtain a binary segmentation mask. Per-image Dice, correction-area
ratio, and performance category were then computed against the
ground-truth mask.

For the matched label-efficiency comparison, the random-forest ranking
model was evaluated using the same group-disjoint fold assignments and
nominal label fractions as the U-Net. For each fraction
$\rho\in\mathcal{P}$ and each fold, candidate Dice targets were
available only for the corresponding labeled fitting subset.
Candidate-mask generation was unchanged across fractions, and the same
random-forest hyperparameters, feature set, and deterministic seeding
scheme were used throughout.

\subsection{Evaluation Metrics and Correction-Area Ratio}

Segmentation overlap was quantified using the Dice similarity coefficient~\cite{dice1945measures}:
\begin{equation}
\mathrm{Dice}(\hat{M}, M)
=
\frac{2|\hat{M} \cap M|}{|\hat{M}| + |M|}.
\end{equation}
For candidate ranking, the primary overlap metric was the Dice of the Top-1 selected candidate. We also reported mean and median Dice, the proportions of images with Dice at least $0.5$ and $0.7$, the candidate-pool oracle, and the best Dice among the top $K$ ranked masks. For the supervised U-Net comparison, we reported mean Dice, median Dice, correction-area ratio, and performance-category percentages. 

Dice measures segmentation overlap, whereas the amount of mask area that differs from the ground truth provides complementary information about potential manual correction. For an output mask $\hat{M}$ and ground-truth mask $M$, the correction area was defined as their symmetric difference:
\begin{equation}
A_{\mathrm{corr}}(\hat{M}, M)
=
|\hat{M} \triangle M|
=
|\hat{M} \setminus M| + |M \setminus \hat{M}|.
\end{equation}
The correction-area ratio normalized this area by the ground-truth mask area:
\begin{equation}
R_{\mathrm{corr}}
=
\frac{A_{\mathrm{corr}}(\hat{M}, M)}{|M|}.
\end{equation}
Lower values indicate less discrepant mask area relative to the ground-truth area. This ratio is a proxy for annotation burden and does not directly measure human editing effort.

A candidate-generation failure was defined as an image for which no
generated candidate mask achieved Dice $\geq 0.5$, equivalently,

\begin{equation}
D_i^{\mathrm{oracle}} < 0.5.
\end{equation}

A ranking failure was defined as an image for which the candidate pool contained at least one mask with Dice of 0.5 or greater, but the ranking model selected a Top-1 mask with Dice below 0.5:
\begin{equation}
D_i^{\mathrm{oracle}} \geq 0.5
\quad \mathrm{and} \quad
D_i^{\mathrm{top1}} < 0.5,
\end{equation}
where $D_i^{\mathrm{oracle}}$ is the candidate-pool oracle Dice and $D_i^{\mathrm{top1}}$ is the Dice of the selected Top-1 candidate.

For U-Net low-label analysis, severe failure was defined as Dice $<0.5$, partial success as $0.5\leq\mathrm{Dice}<0.7$, and success as Dice $\geq0.7$.

\section{Results}
\label{sec:results}

\subsection{Feature Distributions for Ground-Truth Masks and Random Controls}

The feature-separability analysis compared image-appearance and shape
descriptors computed from ground-truth carotid masks and random ellipse
controls. Ring contrast and boundary-gradient magnitude showed the
clearest distributional differences between the two groups
(Fig.~\ref{fig:feature_separability}). Random ellipse controls also
showed higher eccentricity and solidity distributions, whereas the
inside-mean distributions showed greater overlap.

\subsection{Candidate-Pool Coverage}

\begin{figure}
    \centering
    \includegraphics[width=0.95\textwidth]{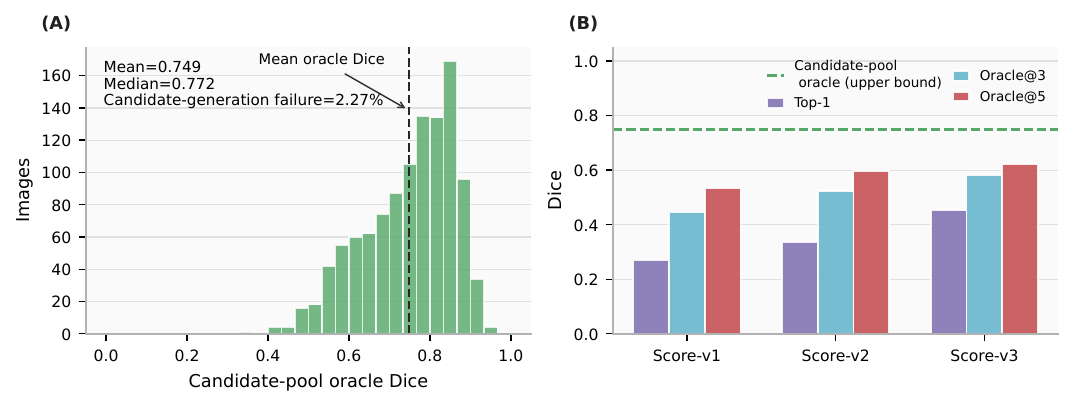}
    \caption{Candidate-pool coverage and rule-based scoring performance.
    (A) Distribution of candidate-pool oracle Dice. Mean and median oracle
    Dice were 0.749 and 0.772, respectively; candidate-generation failure
    occurred in 2.27\% of images. (B) Top-1, oracle at 3, and oracle at 5
    Dice for Score-v1, Score-v2, and Score-v3. The dashed line denotes the
    candidate-pool oracle.}
    \label{fig:candidate_pool_ranking}
\end{figure}

Automatic candidate-mask generation produced approximately 84 retained
candidates per image on average. Across the 1100 CCAUI images, the
candidate-pool oracle Dice had a mean of 0.749 and a median of 0.772.
Candidate-generation failure ($D_i^{\mathrm{oracle}}<0.5$) occurred in
25 images, corresponding to 2.27\% of the dataset
(Fig.~\ref{fig:candidate_pool_ranking}A).

\subsection{Rule-Based Candidate Scoring}

Mean Top-1 Dice increased from 0.269 for Score-v1 to 0.335 for
Score-v2 and 0.455 for Score-v3
(Fig.~\ref{fig:candidate_pool_ranking}B). The candidate-pool oracle
Dice was 0.749. For Score-v3, oracle at 3 was 0.581 and oracle at 5
was 0.622, compared with a Top-1 Dice of 0.455.

\subsection{Learned Ranking Model Comparison}

\begin{figure}[t]
    \centering
    \includegraphics[width=\columnwidth]{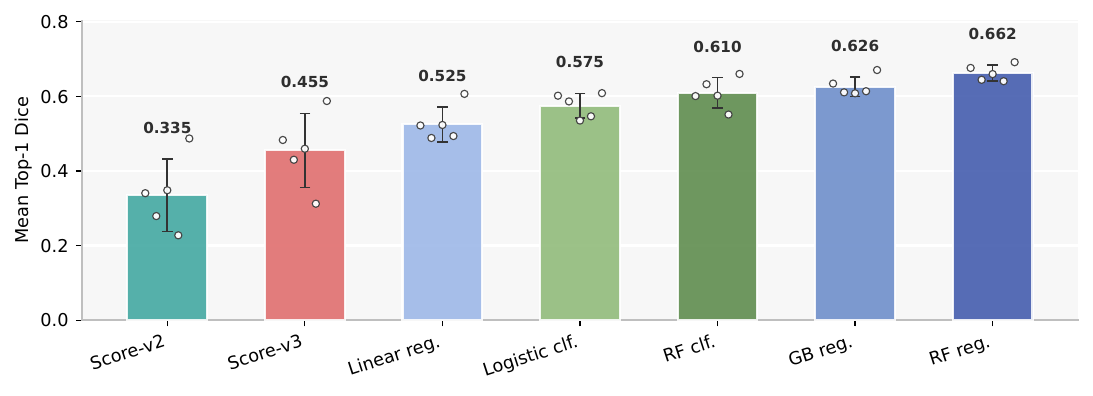}
    \caption{Rule-based and learned ranking model comparison under
    group-disjoint five-fold cross-validation. Bars show mean Top-1 Dice
    for each ranking method; individual fold results are overlaid.}
    \label{fig:ranker_comparison}
\end{figure}

Learned ranking models were evaluated using group-disjoint five-fold
cross-validation. The random-forest regressor achieved the highest
mean Top-1 Dice of 0.662 (Fig.~\ref{fig:ranker_comparison}).

The gradient-boosting regressor
and random-forest classifier achieved mean Top-1 Dice values of 0.626
and 0.610, respectively. The random-forest regressor also achieved a
correction-area ratio of 0.561. Relative to Score-v3, its mean Top-1
Dice was higher by 0.207 and its correction-area ratio decreased from
0.977 to 0.561.

\subsection{Feature-Group Ablation}

\begin{figure}
    \centering
    \includegraphics[width=0.95\textwidth]{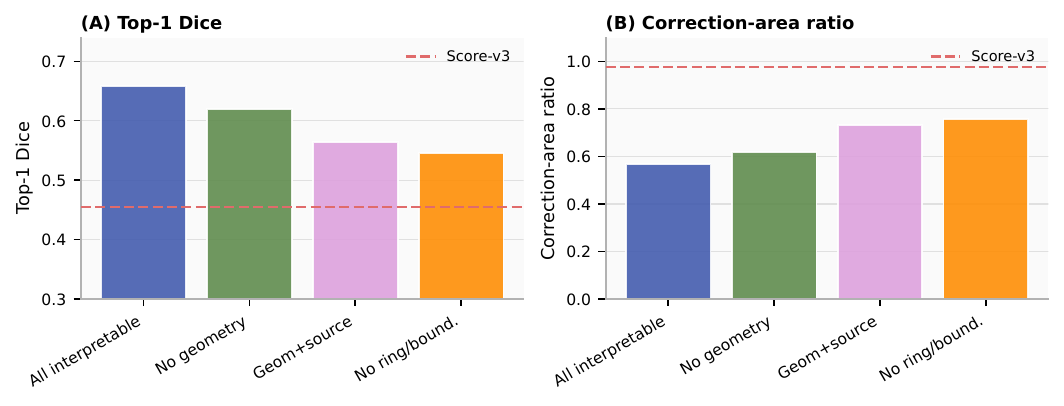}
        \caption{Feature-group ablation of the random-forest regressor.
        (A) Mean Top-1 Dice for the four feature configurations.
        (B) Mean correction-area ratio. Dashed lines denote the Score-v3
        reference values.}
    \label{fig:feature_group_ablation}
\end{figure}

Feature-group ablation results are summarized in
Table~\ref{tab:feature_group_ablation} and
Fig.~\ref{fig:feature_group_ablation}.

\begin{table}
\centering
\caption{Feature-group ablation of the random-forest regressor using
interpretable candidate features. Top-1 Dice and correction-area ratio
are reported as mean $\pm$ fold-level standard deviation across five
group-disjoint folds. Median Dice and the fraction of images with
Top-1 Dice $\geq0.7$ are aggregate held-out test-set summaries.
Ranking failures are aggregate counts and percentages across all
held-out test images and are defined as
$D_i^{\mathrm{oracle}}\geq0.5$ and
$D_i^{\mathrm{top1}}<0.5$.}
\label{tab:feature_group_ablation}
\begin{adjustbox}{max width=\textwidth}
\begin{tabular}{lccccc}
\toprule
Feature set
& Top-1 Dice
& Median Dice
& Top-1 Dice $\geq0.7$
& Correction-area ratio
& Ranking failures, n (\%) \\
\midrule
All interpretable features & 0.662 $\pm$ 0.021 & 0.752 & 0.610 & 0.561 $\pm$ 0.027 & 179 (16.3) \\
No geometry & 0.619 $\pm$ 0.030 & 0.729 & 0.552 & 0.619 $\pm$ 0.039 & 236 (21.5) \\
No ring/boundary & 0.546 $\pm$ 0.055 & 0.732 & 0.548 & 0.758 $\pm$ 0.095 & 341 (31.0) \\
Geometry + source only & 0.564 $\pm$ 0.035 & 0.736 & 0.560 & 0.733 $\pm$ 0.055 & 312 (28.4) \\
\bottomrule
\end{tabular}
\end{adjustbox}
\end{table}

The full interpretable feature set achieved a mean Top-1 Dice of
0.662 $\pm$ 0.021 and a correction-area ratio of
0.561 $\pm$ 0.027 across five group-disjoint folds. Removing geometry
reduced mean Top-1 Dice to 0.619 $\pm$ 0.030 and increased the
correction-area ratio to 0.619 $\pm$ 0.039; ranking failures increased
from 179 to 236. Removing ring-contrast and boundary-support descriptors
produced the largest change, with mean Top-1 Dice decreasing to
0.546 $\pm$ 0.055, correction-area ratio increasing to
0.758 $\pm$ 0.095, and ranking failures increasing to 341. The
geometry-plus-source configuration achieved a mean Top-1 Dice of
0.564 $\pm$ 0.035, a correction-area ratio of
0.733 $\pm$ 0.055, and 312 ranking failures.

\subsection{Low-Label Comparison With Supervised U-Net}

\begin{figure}
    \centering
    \includegraphics[width=0.95\textwidth]{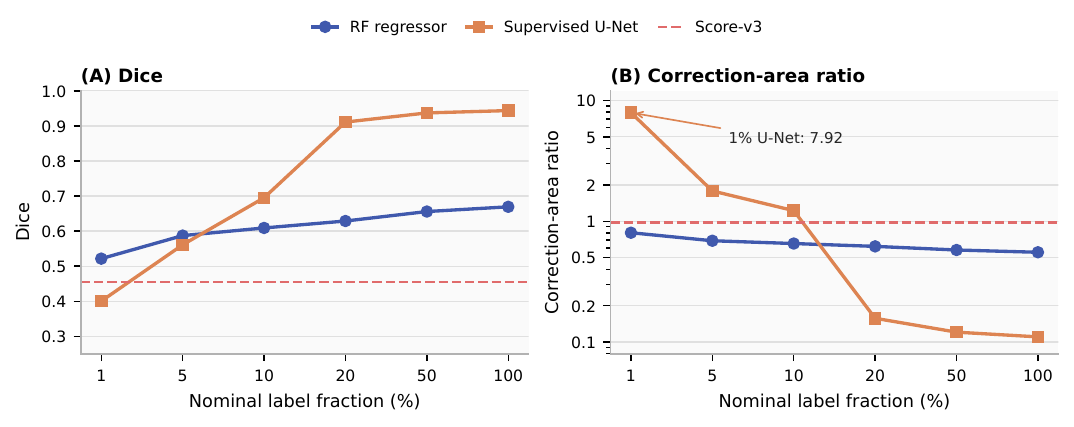}
    \caption{Low-label comparison between the random-forest ranking model
    and the supervised U-Net. (A) Mean Dice across nominal label fractions.
    (B) Correction-area ratio on a logarithmic scale. The dashed line
    denotes the Score-v3 reference value.}
    \label{fig:unet_vs_ranker}
\end{figure}

The learned ranking model and supervised U-Net were compared under the
same group-disjoint fold assignments and nominal label fractions
(Table~\ref{tab:unet_vs_ranker} and
Fig.~\ref{fig:unet_vs_ranker}).

\begin{table}
\centering
\caption{Low-label comparison between the random-forest regressor and the supervised U-Net baseline. Severe failure is defined as
Dice $<0.5$. U-Net values are based on one label-subsampling repeat
per nominal label fraction and are reported as sampled point estimates.
The 100\% random-forest result differs slightly from the primary
learned-ranking result in Fig.~\ref{fig:ranker_comparison} because the
low-label experiment uses only the fitting subset of each fold for
ranking-model training.}
\label{tab:unet_vs_ranker}
\begin{adjustbox}{max width=\textwidth}
\begin{tabular}{lccccc}
\toprule
Nominal label fraction (\%)
& RF Dice
& U-Net Dice
& RF corr. ratio
& U-Net corr. ratio
& U-Net severe failure (\%) \\
\midrule
1   & 0.521 & 0.400 & 0.804 & 7.920 & 63.1 \\
5   & 0.587 & 0.561 & 0.690 & 1.782 & 45.6 \\
10  & 0.609 & 0.695 & 0.654 & 1.224 & 24.7 \\
20  & 0.629 & 0.911 & 0.620 & 0.157 & 2.0 \\
50  & 0.656 & 0.937 & 0.578 & 0.121 & 0.6 \\
100 & 0.669 & 0.944 & 0.554 & 0.111 & 0.3 \\
\bottomrule
\end{tabular}
\end{adjustbox}
\end{table}

At the 1\% nominal label fraction, the learned ranking model achieved a
mean Dice of 0.521 and a correction-area ratio of 0.804, compared with
0.400 and 7.920, respectively, for the U-Net. The U-Net severe-failure
rate was 63.1\%. At the 5\% nominal label fraction, mean Dice was
0.587 for the learned ranking model and 0.561 for the U-Net, with
correction-area ratios of 0.690 and 1.782, respectively.

At the 10\% nominal label fraction, the U-Net achieved a higher mean
Dice than the learned ranking model (0.695 versus 0.609), whereas the
learned ranking model had the lower correction-area ratio
(0.654 versus 1.224). At the 20\%, 50\%, and 100\% nominal label
fractions, the U-Net had both higher mean Dice and lower correction-area
ratio than the learned ranking model.

The U-Net severe-failure rate was 63.1\%, 45.6\%, 24.7\%, 2.0\%,
0.6\%, and 0.3\% at the 1\%, 5\%, 10\%, 20\%, 50\%, and 100\%
nominal label fractions, respectively
(Table~\ref{tab:unet_failure_counts}). These U-Net results are based on
one label-subsampling repeat per fraction and are reported as sampled
point estimates.

\begin{table}
\centering
\caption{U-Net performance categories across nominal label fractions.
Severe failure is defined as Dice $<0.5$, partial success as
$0.5\leq D<0.7$, and success as $D\geq0.7$. Values were obtained
from one label-subsampling repeat per nominal label fraction.}
\label{tab:unet_failure_counts}
\begin{adjustbox}{max width=\textwidth}
\begin{tabular}{lcccccc}
\toprule
Nominal label fraction (\%) & Severe failure & Partial success & Success & Severe failure (\%) & Partial success (\%) & Success (\%) \\
\midrule
1 & 694 & 173 & 233 & 63.1 & 15.7 & 21.2 \\
5 & 502 & 212 & 386 & 45.6 & 19.3 & 35.1 \\
10 & 272 & 160 & 668 & 24.7 & 14.5 & 60.7 \\
20 & 22 & 22 & 1056 & 2.0 & 2.0 & 96.0 \\
50 & 7 & 14 & 1079 & 0.6 & 1.3 & 98.1 \\
100 & 3 & 12 & 1085 & 0.3 & 1.1 & 98.6 \\
\bottomrule
\end{tabular}
\end{adjustbox}
\end{table}

\subsection{Qualitative Candidate-Selection Examples}

\begin{figure}
    \centering
    \includegraphics[width=0.95\textwidth]{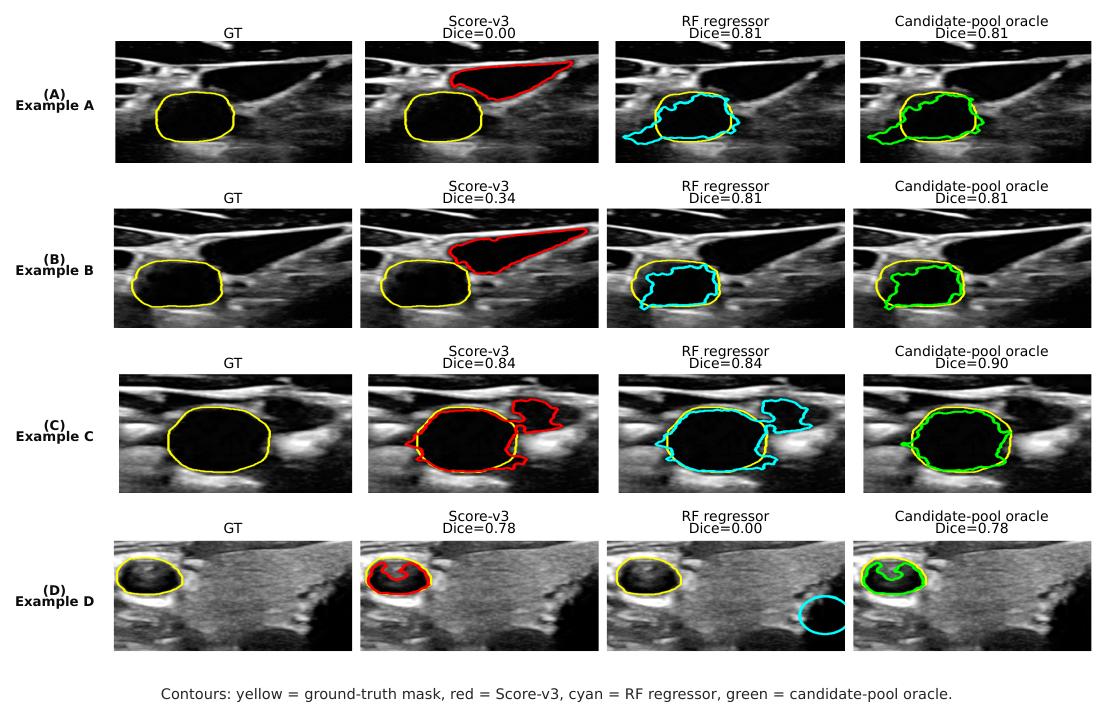}
    \caption{Qualitative examples of candidate selection. Yellow contours
    denote ground-truth masks, red contours denote Score-v3 selections,
    cyan contours denote random-forest regressor selections, and green
    contours denote candidate-pool oracle masks. (A) Score-v3 Dice 0.00,
    random-forest Dice 0.81, and oracle Dice 0.81. (B) Corresponding Dice
    values were 0.34, 0.81, and 0.81. (C) Corresponding Dice values were
    0.84, 0.84, and 0.90. (D) Corresponding Dice values were 0.78, 0.00,
    and 0.78.}
    \label{fig:qualitative_examples}
\end{figure}

Figure~\ref{fig:qualitative_examples} shows four qualitative
candidate-selection examples. In panel A, Score-v3 selected an
off-target mask with Dice 0.00, whereas the random-forest regressor
selected a mask with Dice 0.81, equal to the candidate-pool oracle.
In panel B, Dice increased from 0.34 for Score-v3 to 0.81 for the
random-forest regressor. In panel C, both Score-v3 and the
random-forest regressor achieved Dice 0.84, compared with an oracle
Dice of 0.90. In panel D, Score-v3 achieved Dice 0.78, whereas the
random-forest regressor selected an off-target region with Dice 0.00;
the candidate-pool oracle Dice was 0.78.

\section{Discussion}
\label{sec:discussion}

\subsection{Principal Findings}

This study evaluated an interpretable candidate-ranking framework for
label-efficient carotid ultrasound annotation assistance. The results
separate two components of performance: candidate-pool coverage and
candidate selection. Automatic candidate-mask generation achieved a
mean candidate-pool oracle Dice of 0.749, with candidate-generation
failure in 2.27\% of images. The gap between oracle performance and
automatic Top-1 selection indicates that candidate selection remained
an important source of error after candidate generation.

Rule-based Score-v3 achieved a mean Top-1 Dice of 0.455, whereas the
random-forest regressor achieved 0.662 and reduced the correction-area
ratio from 0.977 to 0.561. Feature-group ablation produced the largest
performance decrease when ring-contrast and boundary-support
descriptors were removed. In the supervised comparison, the
random-forest regressor achieved higher Dice and lower correction-area
ratio than the U-Net at the 1\% and 5\% nominal label fractions. At the
10\% nominal label fraction, the U-Net achieved higher Dice, whereas
the random-forest regressor retained the lower correction-area ratio.
At 20\% nominal labels and above, the U-Net achieved both higher Dice
and lower correction-area ratio. These findings define a limited
operating range for candidate ranking rather than supporting it as a
replacement for fully supervised segmentation.

\subsection{Candidate Generation and Ranking}

The candidate-pool oracle provides a direct measure of the coverage
available before automatic ranking. The mean oracle Dice of 0.749 and
the 2.27\% candidate-generation failure rate indicate that the combined
candidate pool contained a relatively high-overlap mask for most
images. The lower Top-1 Dice obtained by both rule-based and learned
ranking shows that the presence of a suitable candidate does not
guarantee that it will be selected automatically. Separating these two
stages therefore provides a useful way to distinguish errors caused by
candidate generation from errors caused by candidate selection.

The two candidate-generation mechanisms were designed to provide
different forms of coverage. Threshold-based candidate masks depend on
image intensity and connectivity, whereas ellipse-grid candidate masks
provide shape-constrained alternatives based on a simple
transverse-vessel prior. The present experiments evaluated their
combined candidate pool rather than the independent contribution of
each mechanism. The low overall candidate-generation failure rate
therefore supports the adequacy of the combined pool in this dataset,
but does not establish which mechanism was responsible for a successful
candidate in a particular image.

The ranking stage was based on explicit image-appearance,
boundary-support, geometric, context/consistency, and
candidate-generation source descriptors. Feature-group ablation showed
that removing ring-contrast and boundary-support descriptors produced
the largest decrease in Top-1 Dice and the largest increase in
correction-area ratio and ranking failures. This result is consistent
with the appearance of transverse carotid B-mode images, in which the
lumen is often locally hypoechoic and portions of the vessel boundary
may be supported by local gradients. The weaker performance of the
geometry-plus-source configuration indicates that these descriptors
alone did not match the performance obtained when local image evidence
was also included.

Because the descriptors are computed explicitly for each candidate,
their contributions can be examined at the feature-group level. This
provides a practical way to analyze the measured properties associated
with successful and unsuccessful candidate selection. However, the
present study did not evaluate whether such feature-level information
would improve human decision making during annotation. Candidate-generation failures motivate future work on broader candidate families,
such as rotated ellipses or deformable shape models
~\cite{cootes1995active}, whereas ranking failures motivate work on
candidate features, ranking-model training, and uncertainty-aware
selection~\cite{gal2016dropout}.

\subsection{Relationship to Supervised U-Net}

The comparison with the supervised U-Net clarifies how the relative
performance of candidate ranking changed with the amount of labeled
training data. At the 1\% nominal label fraction, the random-forest
regressor achieved a mean Dice of 0.521 compared with 0.400 for the
U-Net, and the corresponding correction-area ratios were 0.804 and
7.920. At 5\%, the Dice values were 0.587 and 0.561, respectively, with
correction-area ratios of 0.690 and 1.782. Severe U-Net failures were
also frequent at these two settings, occurring in 63.1\% and 45.6\% of
test images, respectively.

One possible explanation for this difference is that the two methods
solve different prediction problems under limited supervision. The
U-Net learns a direct pixel-wise image-to-mask mapping, whereas the
ranking model selects among candidate masks generated independently of
the ranking labels. Restricting selection to a finite candidate pool
changes the output space available to the model. The present
experiments, however, were not designed to isolate the mechanism
responsible for the observed low-label differences, and the comparison
should therefore be interpreted empirically rather than as evidence of
an inherent advantage of one model class.

The relative ordering also depended on the evaluation metric. The Dice
crossover occurred between the 5\% and 10\% nominal label fractions:
at 10\%, the U-Net achieved a mean Dice of 0.695 compared with 0.609
for the random-forest regressor. The correction-area crossover occurred
later, between the 10\% and 20\% settings; at 10\%, the random-forest
regressor still had the lower correction-area ratio (0.654 versus
1.224). At 20\%, the U-Net achieved both higher Dice (0.911 versus
0.629) and lower correction-area ratio (0.157 versus 0.620). Within
the present dataset and experimental protocol, these results indicate
that the supervised U-Net became the stronger alternative once the
nominal label fraction reached 20\% or more.

\subsection{Annotation-Assistance Implications}

Dice and correction-area ratio describe different aspects of agreement
with the ground-truth mask. Dice measures spatial overlap, whereas the
correction-area ratio measures the symmetric-difference area relative
to the ground-truth area. The different crossover points observed for
these metrics show that conclusions about relative performance can
depend on the evaluation measure. In particular, a method with lower
Dice can still have a smaller discrepant area, as observed for the
random-forest regressor at the 10\% nominal label fraction.

The correction-area ratio should nevertheless be interpreted only as a
proxy for potential annotation burden. It does not measure editing time,
number of corrective interactions, cognitive effort, or user
preference. The qualitative examples similarly illustrate several
selection outcomes---including improvement over Score-v3, comparable
selection by the two ranking approaches, and ranking failure---but they
do not establish a reduction in human annotation effort. A prospective
user study would be required to determine whether candidate
initialization reduces actual editing time or the number of corrective
interactions.

The observed label-dependent crossover suggests a possible staged
annotation workflow. When only a small labeled set is available,
candidate generation and ranking could provide an initial mask for
acceptance, correction, or rejection. As additional ground-truth masks
are collected, a supervised segmentation model can be trained and its
performance reassessed against the candidate-ranking approach. This
workflow is consistent with the intended use of the proposed method as
annotation assistance rather than fully automatic segmentation, but it
was not evaluated prospectively in the present study.

\subsection{Limitations and Future Work}

This study has two main limitations. First, the experiments were
performed on a single public carotid ultrasound dataset. External
validation on datasets acquired with different scanners, imaging
protocols, image-export pipelines, and annotation conventions is needed
to determine the generalizability of the framework. In addition, the
ellipse-grid candidate-generation prior was designed for transverse
vessel-like structures and would require modification for other
anatomical targets or imaging views.

Second, the evaluation of the low-label and annotation-assistance
settings remains limited. The supervised U-Net used one
label-subsampling repeat per nominal label fraction, so the reported
low-label results should be interpreted as sampled point estimates
rather than estimates of sampling variability. In addition, no
prospective human annotation study was performed; the correction-area
ratio therefore remains a proxy for potential annotation burden rather
than a direct measure of editing time or effort. Future work should
include repeated low-label sampling, external validation, and reader
studies with expert annotators.
\section*{Funding}

This work was not supported by external funding.
\section{Conclusion}
\label{sec:conclusion}

This study presented an interpretable candidate-ranking framework for
label-efficient carotid ultrasound annotation assistance. On 1100
CCAUI images evaluated using group-disjoint five-fold cross-validation,
automatic candidate-mask generation achieved a mean candidate-pool
oracle Dice of 0.749, with candidate-generation failure in 2.27\% of
images. Rule-based Score-v3 achieved a mean Top-1 Dice of 0.455,
whereas the random-forest regressor achieved 0.662 and reduced the
correction-area ratio from 0.977 to 0.561. Feature-group ablation showed
the largest performance decrease when ring-contrast and
boundary-support descriptors were removed, indicating that local image
evidence contributed substantially to candidate selection.

The comparison with the supervised U-Net showed that the relative
performance of the two approaches depended on the available label
budget. The random-forest regressor achieved higher Dice and lower
correction-area ratio at the 1\% and 5\% nominal label fractions,
whereas the U-Net achieved both higher Dice and lower correction-area
ratio at 20\% nominal labels and above. These results support candidate
ranking as an annotation-assistance strategy when dense labels are
very limited, rather than as a replacement for fully supervised
segmentation. External validation and prospective annotation studies
are needed to determine whether this approach reduces annotation effort
in practice.

\bibliographystyle{unsrt}
\bibliography{references}

@article{wang2022medical,
  title={Medical image segmentation using deep learning: A survey},
  author={Wang, Risheng and Lei, Tao and Cui, Ruixia and Zhang, Bingtao and Meng, Hongying and Nandi, Asoke K},
  journal={IET image processing},
  volume={16},
  number={5},
  pages={1243--1267},
  year={2022},
  publisher={Wiley Online Library}
}

@article{hesamian2019deep,
  title={Deep learning techniques for medical image segmentation: achievements and challenges},
  author={Hesamian, Mohammad Hesam and Jia, Wenjing and He, Xiangjian and Kennedy, Paul},
  journal={Journal of digital imaging},
  volume={32},
  number={4},
  pages={582--596},
  year={2019},
  publisher={Springer}
}

@article{minaee2021image,
  title={Image segmentation using deep learning: A survey},
  author={Minaee, Shervin and Boykov, Yuri and Porikli, Fatih and Plaza, Antonio and Kehtarnavaz, Nasser and Terzopoulos, Demetri},
  journal={IEEE transactions on pattern analysis and machine intelligence},
  volume={44},
  number={7},
  pages={3523--3542},
  year={2021},
  publisher={IEEE}
}

@article{liu2021review,
  title={A review of deep-learning-based medical image segmentation methods},
  author={Liu, Xiangbin and Song, Liping and Liu, Shuai and Zhang, Yudong},
  journal={Sustainability},
  volume={13},
  number={3},
  pages={1224},
  year={2021},
  publisher={MDPI}
}

@article{xu2024advances,
  title={Advances in medical image segmentation: A comprehensive review of traditional, deep learning and hybrid approaches},
  author={Xu, Yan and Quan, Rixiang and Xu, Weiting and Huang, Yi and Chen, Xiaolong and Liu, Fengyuan},
  journal={Bioengineering},
  volume={11},
  number={10},
  pages={1034},
  year={2024},
  publisher={MDPI}
}

@article{de2008measurement,
  title={Measurement of carotid intima--media thickness to assess progression and regression of atherosclerosis},
  author={De Groot, Eric and Van Leuven, Sander I and Duivenvoorden, Rapha{\"e}l and Meuwese, Marijn C and Akdim, Fatima and Bots, Michiel L and Kastelein, John JP},
  journal={Nature clinical practice Cardiovascular medicine},
  volume={5},
  number={5},
  pages={280--288},
  year={2008},
  publisher={Nature Publishing Group UK London}
}

@article{kyriacou2010review,
  title={A review of noninvasive ultrasound image processing methods in the analysis of carotid plaque morphology for the assessment of stroke risk},
  author={Kyriacou, Efthyvoulos C and Pattichis, Constantinos and Pattichis, Marios and Loizou, Christos and Christodoulou, Christodoulos and Kakkos, Stavros K and Nicolaides, Andrew},
  journal={IEEE Transactions on Information Technology in Biomedicine},
  volume={14},
  number={4},
  pages={1027--1038},
  year={2010},
  publisher={IEEE}
}

@article{latha2020carotid,
  title={Carotid artery ultrasound image analysis: A review of the literature},
  author={Latha, S and Samiappan, Dhanalakshmi and Kumar, R},
  journal={Proceedings of the institution of mechanical engineers, Part H: journal of engineering in medicine},
  volume={234},
  number={5},
  pages={417--443},
  year={2020},
  publisher={SAGE Publications Sage UK: London, England}
}

@article{jain2024exploring,
  title={Exploring deep learning for carotid artery plaque segmentation: atherosclerosis to cardiovascular risk biomarkers},
  author={Jain, Pankaj Kumar and Tadepalli, Kalyan V and Roy, Sudipta and Sharma, Neeraj},
  journal={Multimedia Tools and Applications},
  volume={83},
  number={14},
  pages={42765--42797},
  year={2024},
  publisher={Springer}
}

@inproceedings{xie2020vessel,
  title={Vessel lumen segmentation in carotid artery ultrasounds with the U-Net convolutional neural network},
  author={Xie, Meiyan and Li, Yunzhi and Xue, Yunzhe and Huntress, Lauren and Beckerman, William and Rahimi, Saum and Ady, Justin and Roshan, Usman},
  booktitle={2020 IEEE International Conference on Bioinformatics and Biomedicine (BIBM)},
  pages={2680--2684},
  year={2020},
  organization={IEEE}
}

@article{ottakath2023ultrasound,
  title={Ultrasound-based image analysis for predicting carotid artery stenosis risk: A comprehensive review of the problem, techniques, datasets, and future directions},
  author={Ottakath, Najmath and Al-Maadeed, Somaya and Zughaier, Susu M and Elharrouss, Omar and Mohammed, Hanadi Hassen and Chowdhury, Muhammad EH and Bouridane, Ahmed},
  journal={Diagnostics},
  volume={13},
  number={15},
  pages={2614},
  year={2023},
  publisher={MDPI}
}

@inproceedings{ronneberger2015u,
  title={U-net: Convolutional networks for biomedical image segmentation},
  author={Ronneberger, Olaf and Fischer, Philipp and Brox, Thomas},
  booktitle={International Conference on Medical image computing and computer-assisted intervention},
  pages={234--241},
  year={2015},
  organization={Springer}
}

@article{chen2024transunet,
  title={TransUNet: Rethinking the U-Net architecture design for medical image segmentation through the lens of transformers},
  author={Chen, Jieneng and Mei, Jieru and Li, Xianhang and Lu, Yongyi and Yu, Qihang and Wei, Qingyue and Luo, Xiangde and Xie, Yutong and Adeli, Ehsan and Wang, Yan and others},
  journal={Medical Image Analysis},
  volume={97},
  pages={103280},
  year={2024},
  publisher={Elsevier}
}

@inproceedings{cao2022swin,
  title={Swin-unet: Unet-like pure transformer for medical image segmentation},
  author={Cao, Hu and Wang, Yueyue and Chen, Joy and Jiang, Dongsheng and Zhang, Xiaopeng and Tian, Qi and Wang, Manning},
  booktitle={European conference on computer vision},
  pages={205--218},
  year={2022},
  organization={Springer}
}

@article{webb2021comparing,
  title={Comparing deep learning-based automatic segmentation of breast masses to expert interobserver variability in ultrasound imaging},
  author={Webb, Jeremy M and Adusei, Shaheeda A and Wang, Yinong and Samreen, Naziya and Adler, Kalie and Meixner, Duane D and Fazzio, Robert T and Fatemi, Mostafa and Alizad, Azra},
  journal={Computers in biology and medicine},
  volume={139},
  pages={104966},
  year={2021},
  publisher={Elsevier}
}

@article{wu2024calibrate,
  title={Calibrate the inter-observer segmentation uncertainty via diagnosis-first principle},
  author={Wu, Junde and Zhang, Yu and Fang, Huihui and Duan, Lixin and Tan, Mingkui and Yang, Weihua and Wang, Chunhui and Liu, Huiying and Jin, Yueming and Xu, Yanwu},
  journal={IEEE Transactions on Medical Imaging},
  volume={43},
  number={9},
  pages={3331--3342},
  year={2024},
  publisher={IEEE}
}

@dataset{momot2022ccaui,
  author    = {Momot, Agata},
  title     = {Common Carotid Artery Ultrasound Images},
  publisher = {Mendeley Data},
  year      = {2022},
  version   = {V1},
  doi       = {10.17632/d4xt63mgjm.1},
  url       = {https://data.mendeley.com/datasets/d4xt63mgjm/1}
}

@article{wang2022semi,
  title={Semi-supervised medical image segmentation via a tripled-uncertainty guided mean teacher model with contrastive learning},
  author={Wang, Kaiping and Zhan, Bo and Zu, Chen and Wu, Xi and Zhou, Jiliu and Zhou, Luping and Wang, Yan},
  journal={Medical Image Analysis},
  volume={79},
  pages={102447},
  year={2022},
  publisher={Elsevier}
}

@inproceedings{azizi2021big,
  title={Big self-supervised models advance medical image classification},
  author={Azizi, Shekoofeh and Mustafa, Basil and Ryan, Fiona and Beaver, Zachary and Freyberg, Jan and Deaton, Jonathan and Loh, Aaron and Karthikesalingam, Alan and Kornblith, Simon and Chen, Ting and others},
  booktitle={Proceedings of the IEEE/CVF international conference on computer vision},
  pages={3478--3488},
  year={2021}
}

@article{gaillochet2023active,
  title={Active learning for medical image segmentation with stochastic batches},
  author={Gaillochet, M{\'e}lanie and Desrosiers, Christian and Lombaert, Herv{\'e}},
  journal={Medical Image Analysis},
  volume={90},
  pages={102958},
  year={2023},
  publisher={Elsevier}
}

@article{huang2024efficient,
  title={Efficient click-based interactive segmentation for medical image with improved Plain-ViT},
  author={Huang, Mengxing and Zou, Jie and Zhang, Yu and Bhatti, Uzair Aslam and Chen, Jing},
  journal={IEEE Journal of Biomedical and Health Informatics},
  year={2024},
  publisher={IEEE}
}

@article{su2024mutual,
  title={Mutual learning with reliable pseudo label for semi-supervised medical image segmentation},
  author={Su, Jiawei and Luo, Zhiming and Lian, Sheng and Lin, Dazhen and Li, Shaozi},
  journal={Medical Image Analysis},
  volume={94},
  pages={103111},
  year={2024},
  publisher={Elsevier}
}

@article{breiman2001random,
  title={Random forests},
  author={Breiman, Leo},
  journal={Machine learning},
  volume={45},
  number={1},
  pages={5--32},
  year={2001},
  publisher={Springer}
}

@article{friedman2001greedy,
  title={Greedy function approximation: a gradient boosting machine},
  author={Friedman, Jerome H},
  journal={Annals of statistics},
  pages={1189--1232},
  year={2001},
  publisher={JSTOR}
}

@inproceedings{milletari2016v,
  title={V-net: Fully convolutional neural networks for volumetric medical image segmentation},
  author={Milletari, Fausto and Navab, Nassir and Ahmadi, Seyed-Ahmad},
  booktitle={2016 fourth international conference on 3D vision (3DV)},
  pages={565--571},
  year={2016},
  organization={Ieee}
}

@article{loshchilov2017decoupled,
  title={Decoupled weight decay regularization},
  author={Loshchilov, Ilya and Hutter, Frank},
  journal={arXiv preprint arXiv:1711.05101},
  year={2017}
}

@article{dice1945measures,
  author  = {Dice, Lee R.},
  title   = {Measures of the Amount of Ecologic Association Between Species},
  journal = {Ecology},
  volume  = {26},
  number  = {3},
  pages   = {297--302},
  year    = {1945},
  doi     = {10.2307/1932409}
}

@article{cootes1995active,
  title={Active shape models-their training and application},
  author={Cootes, Timothy F and Taylor, Christopher J and Cooper, David H and Graham, Jim},
  journal={Computer vision and image understanding},
  volume={61},
  number={1},
  pages={38--59},
  year={1995},
  publisher={Elsevier}
}

@article{herath2025systematic,
  title={A systematic review of medical image quality assessment},
  author={Herath, HMSS and Herath, HMKKMB and Madusanka, Nuwan and Lee, Byeong-Il},
  journal={Journal of Imaging},
  volume={11},
  number={4},
  pages={100},
  year={2025},
  publisher={MDPI}
}

@article{brattain2018machine,
  title={Machine learning for medical ultrasound: status, methods, and future opportunities},
  author={Brattain, Laura J and Telfer, Brian A and Dhyani, Manish and Grajo, Joseph R and Samir, Anthony E},
  journal={Abdominal radiology},
  volume={43},
  number={4},
  pages={786--799},
  year={2018},
  publisher={Springer}
}

@article{yoon2024domain,
  title={Domain generalization for medical image analysis: A review},
  author={Yoon, Jee Seok and Oh, Kwanseok and Shin, Yooseung and Mazurowski, Maciej A and Suk, Heung-Il},
  journal={Proceedings of the IEEE},
  volume={112},
  number={10},
  pages={1583--1609},
  year={2024},
  publisher={IEEE}
}

@article{kumar2024applications,
  title={Applications, challenges, and future directions of human-in-the-loop learning},
  author={Kumar, Sushant and Datta, Sumit and Singh, Vishakha and Datta, Deepanwita and Singh, Sanjay Kumar and Sharma, Ritesh},
  journal={IEEE Access},
  volume={12},
  pages={75735--75760},
  year={2024},
  publisher={IEEE}
}

@book{monarch2021human,
  title={Human-in-the-Loop Machine Learning: Active learning and annotation for human-centered AI},
  author={Monarch, Robert Munro},
  year={2021},
  publisher={Simon and Schuster}
}

@inproceedings{slabaugh2005graph,
  title={Graph cuts segmentation using an elliptical shape prior},
  author={Slabaugh, Greg and Unal, Gozde},
  booktitle={IEEE International Conference on Image Processing 2005},
  volume={2},
  pages={II--1222},
  year={2005},
  organization={IEEE}
}

@inproceedings{nain2004vessel,
  title={Vessel segmentation using a shape driven flow},
  author={Nain, Delphine and Yezzi, Anthony and Turk, Greg},
  booktitle={International conference on medical image computing and computer-assisted intervention},
  pages={51--59},
  year={2004},
  organization={Springer}
}

@inproceedings{ioffe2015batch,
  title={Batch normalization: Accelerating deep network training by reducing internal covariate shift},
  author={Ioffe, Sergey and Szegedy, Christian},
  booktitle={International conference on machine learning},
  pages={448--456},
  year={2015},
  organization={pmlr}
}

@inproceedings{long2015fully,
  title={Fully convolutional networks for semantic segmentation},
  author={Long, Jonathan and Shelhamer, Evan and Darrell, Trevor},
  booktitle={Proceedings of the IEEE conference on computer vision and pattern recognition},
  pages={3431--3440},
  year={2015}
}

@article{prechelt1998automatic,
  title={Automatic early stopping using cross validation: quantifying the criteria},
  author={Prechelt, Lutz},
  journal={Neural networks},
  volume={11},
  number={4},
  pages={761--767},
  year={1998},
  publisher={Elsevier}
}

@inproceedings{gal2016dropout,
  title={Dropout as a bayesian approximation: Representing model uncertainty in deep learning},
  author={Gal, Yarin and Ghahramani, Zoubin},
  booktitle={international conference on machine learning},
  pages={1050--1059},
  year={2016},
  organization={PMLR}
}

\end{document}